\pdfoutput=1
\documentclass[acmsmall,screen,nonacm]{acmart}
\setcopyright{none}
\usepackage{amsmath,booktabs,tabularx,array,enumitem,microtype,xurl}
\makeatletter
\@ifundefined{hyxmp@parse@acmart}{}{\let\hyxmp@parse@acmart\relax}
\makeatother
\hypersetup{hidelinks,keeppdfinfo}
\newcommand{\contactentry}[2]{\mbox{#1, \href{mailto:#2}{\textcolor{black}{\texttt{#2}}}}}
\newcommand{\ziyuanmail}{ziyuan.wang@ieee.org}
\newcommand{\genliangmail}{sebby@gatech.edu}
\newcommand{\xiaobomail}{xchen@umass.edu}
\newcommand{\chumail}{wallywang@ieee.org}
\title{Do Reported Gains Exceed Seed Noise in RL Post-Training of LLMs?}
\author{Ziyuan Wang}
\affiliation{\institution{Duke University}\city{Durham}\state{North Carolina}\country{USA}}
\email{\ziyuanmail}
\author{Genliang Zhu}
\affiliation{\institution{Accentrust}\city{Vancouver}\country{Canada}}
\affiliation{\institution{Georgia Institute of Technology}\city{Atlanta}\state{Georgia}\country{USA}}
\email{\genliangmail}
\author{Xiaobo Chen}
\affiliation{\institution{University of Massachusetts Amherst}\city{Amherst}\state{Massachusetts}\country{USA}}
\email{\xiaobomail}
\author{Chu Wang}
\affiliation{\institution{Accentrust}\city{Vancouver}\country{Canada}}
\affiliation{\institution{University of Illinois Urbana-Champaign}\city{Urbana}\state{Illinois}\country{USA}}
\email{\chumail}
\authorsaddresses{Author email addresses: \contactentry{Ziyuan~Wang}{\ziyuanmail};
\contactentry{Genliang~Zhu}{\genliangmail};\newline
\contactentry{Xiaobo~Chen}{\xiaobomail}; and \contactentry{Chu~Wang}{\chumail}}

\begin{document}
\begin{abstract}
We ask how often reported gains in reinforcement learning (RL) post-training of large language models (LLMs) come with evidence from independent training runs, and how they compare with seed noise, the variability between such runs. We drew 300 papers at random from the July 2025--June 2026 part of a public list of RL methods, and language-model readers classified each paper's main comparison from the full text with a common manual. Of 292 eligible papers, 31 (10.6\%) explicitly reported repeated training for that comparison. Of the 189 papers reporting some repetition of it, 145 reported repeating only the evaluation, which includes scoring several sampled answers per question. We define the gain in a main comparison as the proposed method's score minus that of its strongest trained baseline. Across the 240 papers where it is a difference in accuracy, success, pass or win rate, the median gain was 1.9 percentage points. To set these gains against seed noise, we compiled 823 published estimates of it from 30 papers into a table by model size and task, in which each paper enters through its median standard deviation. In the eight settings with at least three source papers, the median across papers ranges from 0.60 to 3.26 points. We could match 117 gains to the table by size, task and whether the score averages several benchmarks. Unless a paper reports a mean over more, we count one training run per score. At the median spread of the matched papers, 44 of the 117 (37.6\%) exceeded 1.96 standard errors of the difference between two methods; at the lowest and the highest, the shares were 63.2\% and 1.7\%. For 72 of the 117, whether the gain exceeds seed noise therefore depends on which published spread is assumed. A curve shows how the share among all 240 gains changes with the spread. The paper codes and the variability entries are available as ancillary files.
\end{abstract}
\maketitle
\raggedbottom

\section{Introduction}
In a comparison of 4-billion-parameter (4B) models on six mathematics benchmarks, the RL method DyJR scored 34.1 and its strongest trained baseline, Ex-GRPO, scored 32.6, a gain of 1.5 percentage points. Both scores average three independent training runs, with sample standard deviations of 0.3 and 0.2 points, respectively \cite[Tables~1 and~13]{li2026dyjrpreservingdiversityreinforcement}.

Now consider the same gain measured by sampling four answers per question from a single checkpoint for each method. More answers help estimate the performance of those checkpoints. To learn how much the scores would change if both methods were trained again, we would have to repeat the training runs.

Deep RL research has long documented this problem. Variability of scores across training runs, which we call seed noise and which includes any evaluation noise left in the scores, makes reported improvements hard to interpret \cite{henderson2019deepreinforcementlearningmatters}, the number of seeds determines which differences a comparison can detect \cite{colas2018randomseedsstatisticalpower}, and point estimates from a few runs can lead to different conclusions than a fuller statistical analysis \cite{agarwal2022deepreinforcementlearningedge}. RL is now part of post-training for language models \cite{shao2024deepseekmathpushinglimitsmathematical,lambert2025tulu3pushingfrontiers}, where evaluation adds its own randomness because answers are sampled. Repeated evaluation measures this randomness for one trained model. A small error bar from it therefore says little about how much a score would move under retraining, where the recipe produces a different model each time.

We first audit the evidence for repeated training in a random sample from a public list of RL methods \cite{pan2026rlpapersframeworkcode}. Where a paper prints the scores, we then extract a gain, the signed performance difference between the proposed method and its baseline, using a fixed rule for selecting the method, baseline and score. Finally, we compare those gains with run-to-run spreads from published training experiments, separating single benchmarks from averages across benchmarks.

Only 31 of 292 eligible papers explicitly report repeated training for the main comparison. The median gain is 1.9 points across the 240 papers that report one in percentage points. We can match 117 of these gains to published spreads from papers that share their model size, task and score type. If we take the median spread among those papers, and one training run per score unless a paper reports a mean over more, 37.6\% of the 117 gains exceed 1.96 standard errors of a difference between two methods. The share is 63.2\% with the smallest spread among those papers and 1.7\% with the largest. For papers without a reported spread, we provide a variability table, which summarizes the spreads observed in related settings, and a sensitivity curve, which shows what fraction of gains exceed a comparison threshold as the assumed standard deviation changes. We also give a formula for the spread below which a positive gain clears the threshold.

\section{Related work}
\paragraph{Three sources of variation.}
A reported score can vary because training produces a different model, because decoding produces different answers from a fixed model, or because the evaluation samples different test items. Hochlehnert et al.\ hold released checkpoints fixed and study repeated evaluation and sensitivity to evaluation choices \cite{hochlehnert2025soberlookprogresslanguage}. Evaluation conditions \cite{zhu2026evaluationneedstrategicoverclaiming} and unequal evaluation budgets \cite{wu2026positionhiddencostsmeasurement} can also change conclusions about reasoning gains. Resampling test items addresses uncertainty over the evaluated questions and also leaves the checkpoint fixed.

\paragraph{How much scores vary when training is repeated.}
Several studies measure this variation for configurations that they train themselves. DataFlex-RL compares data policies under matched training seeds and reports intervals for their differences \cite{liang2026dataflexrlevaluationplatformrlvr}, and Lian studies repeated RL training on the Countdown arithmetic task and distinguishes variation across runs from effects of prompts and scoring \cite{lian2026standardevaluationmissessmallmodel}. Li compares post-training algorithms across model scales in one framework with repeated seeds \cite{li2026posttrainingalgorithmsactuallydiffer}, and Khatri et al.\ use three independent runs of one recipe to set an error margin for judging design choices \cite{khatri2025artscalingreinforcementlearning}. Seed effects have also been measured for supervised fine-tuning \cite{bui2025assessingmacromicroeffects}. We use spreads published in 30 papers, three of these studies among them, to compare the scale of variability across settings.

\paragraph{Whether a gain is large enough to detect.}
Bouthillier et al.\ compare published improvements with benchmark variance. They plot leaderboard results on CIFAR-10 and SST-2 over a band estimated from their own reruns, and find that the variance is of the same order as single improvements \cite{bouthillier2021accountingvariancemachinelearning}. They also recommend reporting the probability that one method outperforms another, which motivates our reversal estimate in Section~\ref{sec:reversal}. Verma works out the number of runs a comparison would need, and calculates that at a seed standard deviation of five points, a two-point gain needs about 99 seeds per method for 80\% power \cite{verma2026brokewhypractical}. Card et al.\ ask the corresponding question about test-set size and estimate that 46\% of the improvements claimed in 14 GLUE papers had adequate statistical power \cite{card2020littlepowercomesgreat}. Our comparison covers a random sample of RL post-training papers, uses each paper's own baseline, and takes the standard deviations from published runs in similar settings.

\paragraph{What papers report.}
Marie et al.\ annotate 769 machine translation papers and find that in no year did more than 65\% of the papers perform statistical significance testing \cite{marie2021scientificcredibilitymachinetranslation}. Bethard finds risky uses of random seeds in more than half of 85 ACL Anthology papers \cite{bethard2022needtalkrandomseeds}, and in a survey of 107 selected studies of RL for language models, Sumiea et al.\ find that 5.6\% report random seeds \cite{sumiea2026rlllmsurvey}.

Zhang also separates repeated training from evaluation-only repetition, in 42 credit-assignment papers \cite{zhang2026reasoningagenticcreditassignment}. The papers were selected nonrandomly, and among them repeated training is more common than evaluation-only repetition (10 papers against 7), the reverse of what we find, and most of the 10 are on agent tasks. Chen et al.\ code 114 studies of recursive self-improvement from their full text; of the 90 that apply the label to their own system, 22\% audit two or more reruns of the full loop \cite{chen2026auditingproductrecursionevaluation}.

Other audits rerun the experiments. Lee and Kim audit claims in parameter-efficient fine-tuning by rerunning method comparisons with paired seeds \cite{lee-kim-2026-auditing}, and Choi et al., who find that three of 300 fine-tuned model cards report more than one training run, rerun recipes to study failure rates~\cite{choi2026checkpointrunsrecipecards}.

The audits by Zhang and by Chen et al.\ compare what papers report about repetition. To our knowledge, this is the first study of RL post-training to combine such an audit of a random sample of papers with a table of published training variability and a comparison of the reported gains against it.

\section{Methods}
\subsection{Sampling and scope}
\label{sec:sampling}
The sampling frame is the public paper list of Pan \cite{pan2026rlpapersframeworkcode}, at snapshot \texttt{88c1d6c} of its repository (\url{https://github.com/pth2002/rl-method-tracker}), from which we select the general RL-method category for papers first posted between July 2025 and June 2026 (1,310 papers). We exclude 60 development papers used to refine the coding manual and nine other papers previously read in a pilot. From the remaining 1,241, a procedure fixed in advance draws an ordered random sample of 330 and takes the first 300 with usable full text. The first 300 were all usable, and they form the main sample. We read the arXiv version available on 26 December 2026. Appendix~\ref{app:protocol} gives the sampling seed and timing.

Eligibility requires a paper to propose a training method for language or multimodal language models and to train models with it. The scope includes changes to algorithms, objectives, rewards, sampling, data schedules and credit assignment, as well as preference-based post-training, although few offline preference methods appear here because the frame labels them separately. We exclude analysis-only papers, inference-time methods, pure supervised fine-tuning and theory without training experiments. Eight sampled papers were coded as ineligible, which leaves 292 for the reporting proportions.

\subsection{What counts as repetition}
The main comparison is the proposed method against baselines on task performance. We assign it to one of five mutually exclusive categories, in the following order of precedence (Appendix~\ref{app:manual}):
\begin{enumerate}[leftmargin=*,nosep]
  \item \textbf{Repeated training:} the main comparison uses at least two independent training runs, with evidence that the seeds or runs concern training.
  \item \textbf{Repetition type unclear:} seeds, runs or spreads are reported for the main results, but their source cannot be determined.
  \item \textbf{Evaluation repetition only:} the reported repetition consists of repeated responses, decoding seeds or resampling test items. This includes scores computed from several sampled answers per question, such as avg@$k$, pass@$k$ and best-of-$k$.
  \item \textbf{Explicit single training run:} the paper states that its main results use one training run and does not meet an earlier category.
  \item \textbf{No repetition statement:} none of the above is documented for the main comparison.
\end{enumerate}
A main comparison that is repeated in an appendix counts as repeated training. Repetition confined to a side experiment does not, so papers in the other categories may still repeat training elsewhere. DyJR reports three training runs per method for its main comparison and falls in the first category \cite[Table~13]{li2026dyjrpreservingdiversityreinforcement}.

\subsection{Readers, adjudication and checks}
Claude Haiku 5.5 and GPT-6 Luna independently read each paper with the coding manual. They receive the full text, including appendices, and supply source quotations for their codes. We remove the reference list when the start of the following appendix can be identified, and otherwise keep the full text. Claude Sonnet 5.6 rereads papers with disagreements, unreadable outputs, or evidence of repeated training in either the main comparison or a side experiment. It also reads a random 15\% of the sample, drawn without regard to whether a paper is already due for this third reading.

We use a field-level majority when at least two readers agree. Eligibility, repetition category, gain, unit and both training counts require a decision for every paper, and Claude Opus 5.6 adjudicated the unresolved essential fields from the source text for 11 papers. Other fields without a majority remain missing.

After preliminary results we checked the repetition category again for all 292 papers: GPT-6 Luna reread every paper for this field alone, and GPT-6.1 Terra reread the 179 whose codes or text pointed to seeds or repeated runs, or whose category Luna had changed. Where a rereading differed from the original code, Claude Opus 5.6 decided from the source text (Appendix~\ref{app:protocol}). This second check covered the repetition category only. The gain, its unit, the training counts, the number of base models or datasets on which both methods were trained and the rule for choosing a checkpoint keep their first-round values, set by majority or adjudication. Coding and adjudication were automated, so the agreement rates below measure consistency among readers.

We assessed the initial readers on 60 development papers using the earlier manual and a separate model-generated reference (Appendix~\ref{app:checks}). In the main sample, 288 papers were classified as eligible by both readers. On these, the readers agreed on repeated-training status in 96.9\% (Cohen's $\kappa=0.82$), on all five repetition categories in 82.6\% ($\kappa=0.74$) and on the gain in 85.8\% (247). The third reader reviewed 160 papers, 27 of them only because of the random draw. Appendix~\ref{app:checks} reports the random checks and the results for each initial reader separately.

The authors also used Claude and Codex for programming, experimental workflows, analysis and manuscript preparation.

\subsection{Selecting a gain}
We take one main gain per eligible paper. The rule chooses the first main-text table that compares the proposed method with a trained baseline on task performance, then the first group of rows for one base model that contains both. It selects the leftmost average or overall performance column or, if there is none, the leftmost shared performance column. We subtract the strongest eligible training baseline on the same base model from the best full variant of the proposed method; ablations, untrained models and reference-only rows are excluded. If no qualifying table exists, we use the first main-text sentence or caption that prints both values. We do not read approximate numbers from plots.

For comparison with a common variability scale, we retain gains in accuracy, success, pass or win rates and express them in percentage points. Three of the 240 gains retained are accuracies of reward models, the score on which their papers compare methods, and none of them can be matched to a published spread. Negative differences remain negative, and other scores and missing numeric comparisons are counted separately. The fixed rule limits our discretion, and the selected gain may differ from the one an author emphasizes.

\subsection{A conditional comparison threshold}
Let $g$ be a signed gain and let $s$ denote an assumed standard deviation of a single trained model's measured score, in percentage points. If the printed method and baseline values average $r_1$ and $r_2$ independent training runs, respectively, define
\begin{equation}
  B(s;r_1,r_2)=1.96\,s\sqrt{\frac{1}{r_1}+\frac{1}{r_2}}.
  \label{eq:threshold}
\end{equation}
We count a gain as above the threshold when $g>B$, and say that it exceeds seed noise at the assumed spread $s$. Under a zero mean difference and independent normal scores with known common standard deviation $s$, this positive tail has probability 0.025. In every threshold calculation we set the training count to one when it is unstated or when the score is the best of several runs. An appendix rerun does not increase the count behind a single-run score in the main table, and evaluation repetitions do not enter either training count.

For a positive gain, the same equation gives a boundary, the assumed spread below which the gain clears the threshold:
\begin{equation}
  s_{\ast}=\frac{g}{1.96\sqrt{1/r_1+1/r_2}}.
  \label{eq:boundary}
\end{equation}
A two-point gain has a boundary of 0.72 points for one run per method and 1.25 points for means of three runs per method. Comparing a spread with this boundary is not a significance test. Such a test would also have to account for paired seeds, selection of variants and checkpoint choice.

We report the fraction satisfying $g>B$ over a grid of assumed $s$ values. We also match gains to published variability by model size, task family and score type. A size range and a task family together define a setting, such as mathematics at 5--10 billion parameters. Dividing a setting by score type gives the cells used for matching. A single-benchmark score and an average across distinct benchmarks fall in separate cells, while an average over subsets within one named benchmark remains a single-benchmark score. A match requires at least three independent source papers in the cell; Appendix~\ref{app:lookup} gives thresholds for the ten cells that qualify. We report Wilson 95\% intervals for proportions \cite{Wilson_1927}, which do not include coding error; Section~\ref{sec:matching} examines the uncertainty that comes with the borrowed spreads.

\subsection{Synthesizing training variability}
Unless we say otherwise, \emph{spread} means the standard deviation (SD) of a score across independent training runs of one configuration, and each spread that enters the synthesis is an \emph{entry}. Table~\ref{tab:seed} summarizes the settings with at least three source papers, and Appendix~\ref{app:sources} gives the number and the median of the entries for each source.

The 823 entries come from 30 papers: 20 from the main sample (one of them outside the 292 eligible papers), six development papers and four external multi-seed studies \cite{liang2026dataflexrlevaluationplatformrlvr,lian2026standardevaluationmissessmallmodel,li2026posttrainingalgorithmsactuallydiffer,li2026castnonprivilegedclippedasymmetric}. We had listed five external studies before sampling, and the fifth \cite{khatri2025artscalingreinforcementlearning} has no usable entry.

Claude Sonnet 5.6 first located published spreads in all development and external papers and in the 160 main-sample papers it read, which include every paper where an initial reader had found repeated training. GPT-6.1 Terra then extracted every printed spread from the source papers, with GPT-6 Luna as a second reader, and Claude Opus 5.6 decided from each source table which rows enter.

Entries describe test performance across independent training runs of a fixed configuration, so they include any residual evaluation noise. We exclude standard deviations from repeated evaluation and those whose source does not say whether the seeds concern training or evaluation. We also exclude rows trained only with supervision, copied results, duplicate entries, intermediate checkpoints of the same runs, results restricted to surviving seeds, scores that are not a share of test items, and accuracies of reward models. Preference optimization stays in, as in Section~\ref{sec:sampling}, and so do rows that include failed training runs. When a source prints the overall score of a benchmark, we use that column and drop columns for parts of the same benchmark.

We convert reported standard errors, intervals, ranges or individual run scores to standard deviations when the information permits. An unlabelled $\pm$ is treated as a standard deviation and marked. We correct each standard deviation for its small-sample bias, take a median within each paper, and then take a median across papers, separately for each setting and each cell. Each paper therefore contributes once to a setting or cell, irrespective of how many entries it reports. For sensitivity analyses we replace the median across papers by the minimum or the maximum. We also compute a root mean square (RMS) of the standard deviations within each paper and take the median of these RMS values across papers. Appendix~\ref{app:sd} gives the conversion and aggregation rules.

Within a cell, source papers may use different base models, benchmarks, training budgets and checkpoint rules. We use the range across papers to show how much the interpretation depends on transferring a spread between configurations.

\section{Results}
\label{sec:results}
\subsection{What was repeated?}
Explicit repeated training is reported by 31/292 eligible papers, or 10.6\% (95\% interval 7.6--14.7\%; Table~\ref{tab:repetition}). Counting all 13 unclear cases as repeated training raises the share to 15.1\% (44/292; 11.4--19.6\%). Another 16 papers repeat training only outside the main comparison, in a side experiment or for a single method, and adding them to the 31 gives 16.1\% (47/292; 12.3--20.7\%). Most of the 31 papers use three training runs.

\begin{table}[htbp]
\caption{Repetition of the main comparison in the eligible sample. Categories are mutually exclusive and follow the precedence in the coding manual. The first three rows contain the 189 papers coded as reporting some repetition.}
\label{tab:repetition}
\centering
\small
\setlength{\tabcolsep}{4pt}
\begin{tabular}{@{}p{0.51\linewidth}rr@{}}
\toprule
Reported repetition & Papers & \% of 292\\
\midrule
Repeated training & 31 & 10.6\\
Repetition type unclear & 13 & 4.5\\
Evaluation repetition only & 145 & 49.7\\
Explicit single training run & 9 & 3.1\\
No repetition statement & 94 & 32.2\\
\bottomrule
\end{tabular}
\end{table}

Evaluation repetition accounts for most papers that report some kind of repetition. Among the 189 papers in the first three categories, 145 (76.7\%; 70.2--82.2\%) are evaluation-only, 31 (16.4\%) are repeated-training, and 13 (6.9\%) are unclear. A paper enters this denominator through any reported repetition of its main comparison, including repeated response sampling without a printed error bar. Before we applied one rule to scores such as pass@$k$ in all papers, the evaluation-only count was 116 of 160 (72.5\%; Appendix~\ref{app:protocol}).

Some papers train both methods on several base models or training datasets. Such results describe performance across models and datasets, which is separate from the seed variability of any one comparison, so their count does not enter $r_1$ or $r_2$ in Equation~\ref{eq:threshold}. We count one comparison for each base model or training dataset on which both the method and its strongest baseline were trained. Among the 227 papers with at least one such comparison, the median is two, and 23.8\% have one. For 220 of them the readers also settled how many comparisons favor the method. In 11 of these (5.0\%), the method leads in every one of at least six comparisons, the smallest number for which a unanimous sign test gives a two-sided $p$ below 0.05.

\subsection{Gains and the assumed noise level}
The median gain is 1.9 points across the 240 papers with a difference in accuracy, success, pass or win rates. The remaining 52 eligible papers have no numeric gain under the extraction rule (28) or report the gain in another unit or scale (24). The quartiles are 0.7 and 3.7 points, and the 10th and 90th percentiles are $-0.2$~and~6.6 points. For 12/240 gains (5.0\%), both scores are means over training runs, which lowers the threshold that the gain has to clear. These 12 come from the 31 papers with repeated training. In ten more of the 31, the scores behind the gain are single runs, best runs or unstated, and the other nine have no gain in percentage points. Thirty of the 240 gains are zero or negative and exceed no threshold.

\begin{figure}[htbp]
\centering
\includegraphics[width=0.80\linewidth]{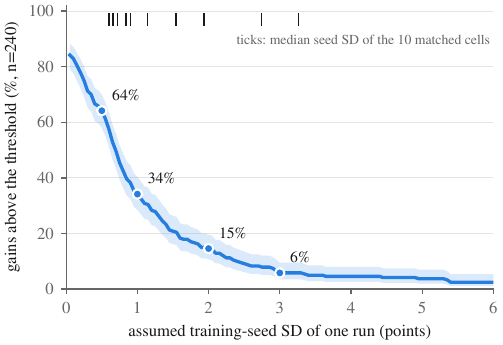}
\caption{Share of the 240 extracted gains above $B(s;r_1,r_2)$ as the assumed single-run standard deviation changes. Shading gives Wilson 95\% intervals. Ticks at the top show the median standard deviations of the ten cells used for matching (Section~\ref{sec:matching}). Each gain uses the training counts assigned to its two scores.}
\label{fig:curve}
\Description{The share above the threshold falls from 64 percent at a spread of half a point to 6 percent at three points.}
\end{figure}

The share of gains above the threshold falls quickly as the assumed standard deviation grows (Figure~\ref{fig:curve}). At $s=0.5$ points, 64.2\% of gains exceed the threshold, and the share is 34.2\% at one point, 14.6\% at two points and 5.8\% at three points. Most of the cell medians lie between 0.5 and 2 points, where the share drops from about two thirds to one seventh.

\subsection{Published variability across and within settings}
Eight model-size and task settings have at least three source papers (Table~\ref{tab:seed}); after splitting them by score type, ten cells have at least three and are used for matching. The medians of the eight settings range from 0.60 points for other reasoning at 5--10 billion parameters to 3.26 for agent tasks at 2--5 billion. Mathematical settings have medians from 0.79 to 1.51 points, and agent settings range from 1.94 to 3.26.

\begin{table}[htbp]
\caption{Across-run standard deviations in percentage points. Each paper contributes its within-setting median; the range is across those paper-level values. ``B'' denotes billions of parameters, and a size range includes its upper bound but not its lower. The first columns combine averages over benchmarks and single benchmarks. The last two give the medians used for matching, with the number of source papers in parentheses; a dash marks fewer than three papers. Sources appear in Appendix~\ref{app:sources}.}
\label{tab:seed}
\centering
\small
\setlength{\tabcolsep}{6pt}
\begin{tabular}{@{}lrrrrr@{}}
\toprule
 & & & & \multicolumn{2}{c}{Median used for matching}\\
\cmidrule(l){5-6}
Setting & Papers & Median & Range & Averages & Single\\
\midrule
$\le$2B, agent tasks & 3 & 2.74 & 1.67--4.95 & -- & 2.74 (3)\\
2--5B, agent tasks & 3 & 3.26 & 1.67--15.71 & -- & 3.26 (3)\\
5--10B, agent tasks & 6 & 1.94 & 1.31--5.75 & -- & 1.94 (6)\\
$\le$2B, math & 10 & 0.79 & 0.48--25.57 & -- & 0.84 (9)\\
2--5B, math & 8 & 1.51 & 0.84--4.14 & 0.90 (4) & 1.54 (6)\\
5--10B, math & 11 & 1.14 & 0.22--15.03 & 0.72 (4) & 1.14 (11)\\
5--10B, mixed suite & 3 & 0.65 & 0.29--1.58 & 0.65 (3) & --\\
5--10B, other reasoning & 5 & 0.60 & 0.24--2.09 & -- & 0.60 (5)\\
\bottomrule
\end{tabular}

\end{table}

Variation within a setting is also large, and in several settings it exceeds the variation between the setting medians. The medians differ by a factor of about five, whereas source papers within the mathematics settings at up to 2B and at 5--10B differ by a factor of more than 50, in part because some of their runs collapsed. The sources behind these medians also use different base models, benchmarks and training budgets, so differences between settings cannot be put down to task or model size alone.

The medians rest on few runs and few papers. The eight settings draw on 692 of the 823 entries. Of these 692, 488 are computed from only three training runs, and three of the eight settings have exactly three source papers. The highest median, 3.26 points for agent tasks at 2--5B, is the middle of three values, 1.67, 3.26 and 15.71.

\subsection{Matching gains to the variability table}
\label{sec:matching}
Matching by size, task and score type covers 117/240 gains (48.8\%; 42.5--55.0\%). Within this subset, 44/117 (37.6\%; 29.4--46.6\%) exceed the threshold using the cell median standard deviation. The share is 63.2\% when every cell takes its minimum, 1.7\% when every cell takes its maximum, and 27.4\% using the median of RMS values (Table~\ref{tab:matched}). The verdict therefore depends on the choice of source paper for 72 of the 117 gains (61.5\%). Of the others, two exceed the threshold even at the largest spread in their cell, and 43 fall short even at the smallest.

The maximum is an extreme choice. In three cells, with 37 gains together, the largest spread exceeds 15 points because runs collapsed or scattered widely. For single mathematics benchmarks at up to 2B parameters, it rests on two runs of one recipe that scored 84.4 and 59.6. Their sample standard deviation is 17.5 points, or 25.6 after the small-sample correction, which puts the threshold at 71 points. The low share is not confined to such sources: in the three cells for averages, the largest spreads are 1.58 to 3.16 points, and none of their 56 gains exceeds the threshold there either. With the second-largest source in every cell, the share is 31/117 (26.5\%).

A paper can supply both a gain and a spread. This is so for eleven of the 117 gains, whose papers are sources of the cell they are matched to. Leaving each such paper's entries out of its own cell gives 43/117 (36.8\%), or 42/116 if the remaining cell must still have three sources.

The Wilson interval covers only the sampling of gains, and the borrowed spreads add more uncertainty than that. When we resample the source papers within each cell with replacement (10,000 draws), the central 95\% of the median-based shares runs from 18.8\% to 51.3\%, because many gains lie close to their threshold. With the main-sample sources alone, 94 gains can be matched and 45 of them (47.9\%) exceed the median-based threshold, against 35 of the same 94 (37.2\%) with all sources. Without the external studies the share is 39/106 (36.8\%).

\begin{table}[htbp]
\caption{Matched gains under alternative summaries of the matching cell. ``Above'' counts gains above the threshold among the same 117 gains, which are 48.8\% of all 240. ``Expected reversals'' is the number of the 100 positive gains expected to have the opposite sign in one new training run of each method (Section~\ref{sec:reversal}; exploratory). The protocol specified all five summaries; the entries and score types behind them were corrected after preliminary results (Table~\ref{tab:amendments}). The final row changes the matching rule and denominator. Intervals are Wilson 95\% intervals.}
\label{tab:matched}
\centering
\small
\setlength{\tabcolsep}{6pt}
\begin{tabular}{@{}lrrr@{}}
\toprule
Within-cell SD & Above & \% [95\% CI] & Expected reversals\\
\midrule
Median (primary) & 44/117 & 37.6 [29.4, 46.6] & 15.5\\
Minimum & 74/117 & 63.2 [54.2, 71.4] & 8.3\\
Maximum & 2/117 & 1.7 [0.5, 6.0] & 35.3\\
Median of RMS values & 32/117 & 27.4 [20.1, 36.1] & 20.3\\
\midrule
Median, types pooled & 48/179 & 26.8 [20.9, 33.7] & --\\
\bottomrule
\end{tabular}

\end{table}

\begin{figure}[htbp]
\centering
\includegraphics[width=0.76\linewidth]{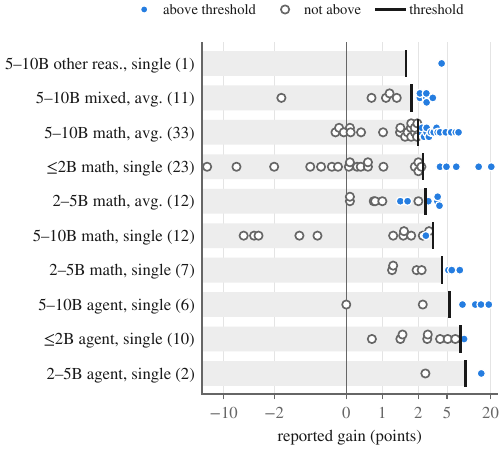}
\caption{The 117 matched gains by model size, task and score type (average or single benchmark; number of gains in parentheses). The black mark is the threshold for one training run per method at the median published standard deviation, and shading covers everything below it. Three blue dots lie in the shaded area, two in ``2--5B math, avg.''\ and one in ``5--10B math, single'', because their printed values average several training runs, which lowers their own threshold. The axis is linear between $-2$ and 2 and logarithmic beyond.}
\label{fig:gains}
\Description{Ten cells of matched gains with a marker for each cell threshold. The largest cell contains 33 mathematics averages for models above five and up to ten billion parameters.}
\end{figure}

The RMS calculation gives greater weight to large spreads within a source paper. In the 5--10B math cell for averages, which has four source papers and contains 33 of the 117 matched gains, one entry covers eight runs of which five collapsed. That entry alone raises the cell's median RMS value from 0.55 to 1.68 points.

Ignoring score type increases coverage to 179 gains, of which 48 (26.8\%) exceed the threshold. Averages over several benchmarks are then compared with spreads that come mostly from single benchmarks, and among the original 117 gains the number above the threshold falls from 44 to 31. For the 33 mathematics averages at 5--10B, the assumed spread rises from 0.72 to 1.14 points.

The number of training runs changes the threshold as well. For the 33 gains averaged across mathematics benchmarks at 5--10B, the median gain is 1.96 points. With one run per method, the cell median of 0.72 points gives a threshold of 1.99 points (Figure~\ref{fig:gains}); with three runs per method, the same assumed spread would give a threshold of 1.15 points.

\subsection{Exploratory analysis of ranking reversals}
\label{sec:reversal}
Rankings can change as seeds are added. In DataFlex-RL, a top-$k$ data policy leads in the original three-seed subset and falls below the baseline when all 12 seeds are used \cite{liang2026dataflexrlevaluationplatformrlvr}. For the matched gains we ask a related question. Suppose each method is trained once more and evaluated on the same benchmarks. We call it a \emph{reversal} if the gain from this fresh pair of runs has the opposite sign to the published gain. Let $\delta$ denote the true mean difference and $v=1/r_1+1/r_2$. Conditional on $\delta$ and a fixed $s$, assume independent differences $g\sim N(\delta,s^2v)$ and $g_{\rm new}\sim N(\delta,2s^2)$. With a flat prior on $\delta$, the posterior is $N(g,s^2v)$, and integrating over $\delta$ gives a predictive variance of $s^2(v+2)$. For $g>0$, the probability of a sign reversal is
\begin{equation}
  \Pr(g_{\rm new}<0\mid g,s,v)=\Phi\!\left(\frac{-g}{s\sqrt{v+2}}\right),
  \label{eq:reversal}
\end{equation}
where $\Phi$ is the standard normal cumulative distribution function. For illustration, $g=1.5$, one run per method and $s=0.72$ points give a predictive probability of about 15\%. This is the chance that one new pair of runs disagrees in sign with the published pair. Under the same assumptions, the chance that the method is truly worse is $\Phi(-g/(s\sqrt{v}))$, or about 7\% here.

The 117 matched comparisons include 100 positive gains. Summing their predictive probabilities gives 15.5 expected reversals under the cell medians, 8.3 under the minima and 35.3 under the maxima (Table~\ref{tab:matched}). A normal prior fitted to the gains gives 14.2 expected reversals at the medians (12.8 without four extreme gains), and one centered at zero gives 16.4. Averaging over source-specific spreads instead gives 18.8 (Appendix~\ref{app:protocol}). These estimates leave out selection for favorable results, which could increase the frequency of reversals.

DyJR shows how much the choice of spread matters for a single comparison \cite[Table~13]{li2026dyjrpreservingdiversityreinforcement}. Its gain of 1.5 points counts as above the threshold in Table~\ref{tab:matched}: its cell, which includes DyJR's own entries, has a median of 0.90 points, and three runs per method give a threshold of 1.45. Without DyJR's entries, the median of the other three sources is 0.97 points, the threshold from the unrounded median is 1.56, and the gain falls just short, with a reversal probability of about 17\%. Using the standard deviations reported for the two compared scores, $s_1=0.3$ and $s_2=0.2$, as fixed inputs instead gives a threshold of $1.96\sqrt{(s_1^2+s_2^2)/3}=0.41$ points. The predictive variance becomes $(s_1^2+s_2^2)(1+1/3)$, which gives a reversal probability below 0.1\%, although this calculation conditions on spreads estimated from just three runs per method. DyJR is one of 11 matched gains whose papers supply entries to their own cell. For nine of the 11, the paper's median spread in the cell and the median of the other papers give the same verdict.

A paper's own spread and the one borrowed from other papers agree less well than these verdicts. For each of the 49 contributions of a paper to a setting in Table~\ref{tab:seed}, we compared the paper's spread with the median of the other papers in that setting. The larger of the two is 1.7 times the smaller at the median and more than twice as large in 22 cases.

\section{Discussion and limitations}
\subsection{What readers can conclude}
To interpret a reported gain, a reader has to know how many independent training runs are behind each score and how much scores vary between runs. When a paper does not report that variation, the variability table supplies a reference.

For a specific comparison, first use the study's own standard deviations across training runs if they are available, with the threshold $1.96\sqrt{s_1^2/r_1+s_2^2/r_2}$. With only a few runs these standard deviations are themselves uncertain, and this threshold is too lenient. Otherwise, find the cell for the model size, task and score type in Table~\ref{tab:thresholds}. The gain clears the threshold when the spread of the cell is below $s_{\ast}$ (Equation~\ref{eq:boundary}). Repeat the check across the range of spreads in the cell. If the verdict changes within that range, it rests on which spread is assumed, and repeated runs of the two methods would give a direct estimate. A gain below the threshold may still be real, and the borrowed spread may not suit the recipe.

\subsection{Reporting changes supported by the audit}
\paragraph{Name what was repeated.}
Report the number of independently trained models, the number of sampled answers per item and the unit used to construct each interval. For example, ``three training runs with four answers per question per run'' distinguishes two sources of variation that ``three seeds'' leaves unresolved.

\paragraph{Attach training counts to the printed values.}
For both the proposed method and its baseline, identify whether the printed score is a single run, a mean across runs or a selected best run. When the repeated comparison appears in an appendix, link it to the corresponding main-table row.

\paragraph{State how the checkpoint was chosen.}
Selecting a checkpoint by test performance can bias the reported score upward. The rule is not stated in 214/292 papers, and the readers did not reach a majority on 15 more. Of the 63 that state it, 29 choose on the test set, 11 on a validation set, and 23 report the final checkpoint.

\subsection{Limits of the evidence}
\paragraph{Coverage and selection.}
The sampling frame covers a defined subset of RL methods through June 2026, and the audit counts documented repetition, so training runs that a paper does not mention remain unobserved. The variability sources additionally require published evidence of repeated runs and may differ systematically from studies without reported spreads. Matching covers 117 of the 240 gains. The median is 1.95 points for these and 1.86 for the 123 unmatched ones, of which 38 are mathematics averages at up to 2B parameters, a cell with only one source. No cell covers code, general language tasks or models above 10B, where no setting has three source papers. Twenty of the papers that supply variability estimates also belong to the main sample, so the papers behind the gains and those behind the spreads overlap.

\paragraph{Measurement and model assumptions.}
Most source standard deviations come from few runs, and coarse matching cannot recover the variability of a specific recipe. They also contain evaluation noise, which we did not estimate separately, so a threshold covers retraining and re-evaluation together. A single standard deviation cannot describe runs that fall into separate groups with very different accuracy, which occur in repeated training of small models \cite{lian2026standardevaluationmissessmallmodel}, and Equation~\ref{eq:threshold} is least reliable there. The curve also depends on the extraction rule, which takes one performance column per paper, and on how each paper chose its checkpoints and variants.

\paragraph{Unstated labels and run counts.}
Five source papers print some spreads as $\pm$ values without a label, which we read as standard deviations. If all of these were standard errors, 40 of the 117 matched gains (34.2\%) would exceed the median-based threshold, and the median for agent tasks at 2--5B would be 5.65 points instead of 3.26. For at least 186 of the 240 gains, and 89 of the 117 matched ones, the paper leaves open whether the scores are single runs or means, and we assume single runs. Where they are means, our threshold is too high and the share above it too low.

\paragraph{Sources of variation left out.}
The threshold and the reversal estimate concern training again and evaluating on the same benchmark. A new set of test items or a new hyperparameter search could add further variation. In the supervised tasks of Bouthillier et al., resampling the data contributes more variance than weight initialization, and hyperparameter search contributes about as much as weight initialization \cite{bouthillier2021accountingvariancemachinelearning}.

\paragraph{Dependence among readers.}
No label was verified by a human. Haiku, Sonnet and the adjudicator share a model family, so some coding errors may be correlated. The checks of the complete extraction and of the repetition categories were made by other instances of the adjudicating model; GPT-6 Astra checked part of the first extraction. Using each initial reader alone gives repeated-training rates of 10.8\% and 9.5\%, with a median gain of 1.9 points for both (Appendix~\ref{app:checks}).

\paragraph{Later corrections.}
Five corrections followed inspection of preliminary results: four to the variability entries and score types, and one to the repetition categories. Appendix~\ref{app:protocol} gives the date and the numerical effect of each.

\section{Conclusion}
In a random sample of 300 papers from a public list of RL post-training methods, 31 of 292 eligible papers explicitly documented repeated training for their main comparison. Of the 189 papers that reported some repetition of that comparison, 145 reported repeating only the evaluation. The median gain was 1.9 percentage points. Of the 117 gains matched to published run-to-run variability, 37.6\% exceeded 1.96 standard errors of the difference at the median spread of their cell, and 27.4\% when large spreads within a source paper counted for more. The share ranged from 63.2\% at the smallest spread in each cell to 1.7\% at the largest, so for 72 of the 117 gains the answer to whether they exceed seed noise depends on which published spread is assumed. To judge a gain directly, readers need the training count and the spread for both sides of the comparison, and a more precise evaluation of one checkpoint cannot supply them.

\paragraph{Data availability.} Two ancillary files accompany this paper: the codes assigned to the 300 sampled papers and the 823 variability entries with their source tables and conversions. The shares, medians and matched results in Section~\ref{sec:results} can be recomputed from them.

\paragraph{Funding and competing interests.} The authors report no external funding or competing interests.

\bibliographystyle{unsrtnat}
\bibliography{references}

\appendix
\section{Coding manual details}
\label{app:manual}
Each paper is coded as one unit. Readers inspect the main text and appendices and attach a verbatim source quotation to every decision that rests on the text, and information that is missing is recorded as missing. Repeated training requires evidence that the repetitions concern training: explicit training language, seeds listed in training hyperparameters, training curves averaged across runs, or a spread in a training-only quantity across those runs. The phrase ``independent runs'' by itself is insufficient. A repeated comparison in an appendix qualifies when it uses the same proposed method, main baseline, base model and benchmark family, whereas repetition on a different small model or in an ablation is a side experiment. A statement about seeds applies to the experiment under whose heading, caption or setup paragraph it stands. A single listed training seed counts as an explicit single run. Besides the nine papers in that category, at least ten others state or list a single training run but also repeat their evaluation, so by precedence they count as evaluation repetition. Repeated answers count as evaluation repetition when they enter a reported score of the main comparison, and not when they are part of training or of one method's own inference procedure.

Gain selection follows the table, model-block, column and row order described in the main text. A qualifying baseline is another trained method evaluated on the same base model; prompting, decoding, the untrained base model, the paper's own ablations and released checkpoints listed only for reference do not qualify. If the table has several full proposed variants, the best value in the chosen column is selected. Subcolumns beneath an average heading are read from left to right. A mean over parts of a single named benchmark counts as one benchmark, and an average over distinct named benchmarks counts as a multi-benchmark column. The treatment of parts of one benchmark was made uniform after preliminary results (Appendix~\ref{app:protocol}).

Training-run counts refer to the two selected printed values. The number of base models or datasets on which both methods were trained could be coded for 234 papers, and the readers counted none in seven of them. Task families are mathematics; code; agent tasks (tools, search, games and other multi-turn environments); general language tasks (instruction following, dialogue, summarization and safety); other reasoning (logic, science, puzzles and visual reasoning); and mixed suites, whose benchmarks span several of these families. Size ranges use total model parameters: at most two billion, above two through five billion, above five through ten billion, and above ten billion. Modality, batch size, training steps and checkpoint selection are recorded where available but are not additional matching dimensions.

\section{Protocol and amendments}
\label{app:protocol}
Dates below are in US Pacific time. The protocol, coding manual and analysis-script hashes were frozen on 26 December 2026 at 12:18 (20:18 UTC), before drawing the main sample, downloading it or reading its papers. The protocol was not publicly registered. The development and pilot papers were already known and excluded. Sampling uses Python's pseudorandom generator with seed \texttt{20261227} and draws without replacement from the sorted list of the 1,241 papers left after those exclusions; the additional random reading uses seed \texttt{20261226}. The protocol requires resolution of essential coding fields before analysis. It also requires at least four size-by-task settings with three independent variability sources before matched comparisons are reported, and eight settings meet that requirement. The matching analysis uses less than the full variability table, because a gain additionally needs a cell with the same score type.

The prespecified expectations were that the upper 95\% interval limit for explicit repeated training would be below 30\%, that evaluation-only repetition would be at least as common as repeated training among repetition categories, and that at most half of matched gains would exceed the median-based threshold. The results meet these expectations: the upper limit is 14.7\%, evaluation-only repetition is more common than repeated training, and 37.6\% of matched gains exceed the threshold. The last holds only for the point estimate, since the range from resampling the source papers reaches 51.3\%. When we designed the study we also considered sampling later papers, checking released code and logs, estimating evaluation noise separately and recommending seed counts. None of these is part of the frozen analysis. The protocol also sets a rule for papers that receive a third reading only because of the random draw: a field is flagged as unreliable if the third reader disagrees with the agreed initial codes on repeated-training status in more than 5\% of these papers, or on the gain in more than 20\%. Neither limit was exceeded.

\paragraph{Before full-text coding: extraction cap.}
At 12:20 on the same day, after the draw but before reading any sampled paper, we raised the cap on spread entries from 12 to 24 per paper. Development checks had shown that stopping at early columns could omit large spreads in later ones. The revised rule prioritizes all benchmark columns for the proposed method and strongest baseline. Development and external papers reaching the original cap were reread and earlier outputs retained.

\paragraph{After preliminary results: source verification.}
Our analysis script had marked the 502 entries of the preliminary table as verified by default, although none had been compared with its source. On 26 December 2026 Claude Opus 5.6 therefore compared all 512 entries that could enter the table, including spreads of zero, with the source tables, captions and run descriptions. The review retained 440 entries unchanged, corrected two run counts and excluded 70 entries (Appendix~\ref{app:checks}). Excluding four zero spreads under the frozen rule left 438 entries. Table~\ref{tab:amendments} shows how this and the next three corrections changed the matched results. These four left the reporting proportions, gain distribution and fixed-$s$ curve unchanged; the fifth, to the repetition categories, changed the reporting proportions.

\begin{table}[htbp]
\caption{Matched results before and after each correction made after preliminary results. ``Entries'' counts spreads, from 32 papers in the preliminary version and 30 in the others. ``Gains'' is the number of the 240 gains that could be matched, and the next four columns give the percentage of these gains above the threshold for different choices of the standard deviation, with the count in parentheses for the median. ``Pooled'' uses the median, ignores score type and is a percentage of 179 gains in every version. The reversal estimate was added after the score-type correction.}
\label{tab:amendments}
\centering
\small
\setlength{\tabcolsep}{4pt}
\begin{tabular}{@{}lrrrrrrrr@{}}
\toprule
 & & & \multicolumn{5}{c}{\% above the threshold, by standard deviation} & Expected\\
\cmidrule(lr){4-8}
Version & Entries & Gains & Median (count) & Min. & Max. & RMS & Pooled & reversals\\
\midrule
Preliminary & 502 & 113 & 36.3 (41) & 64.6 & 1.8 & 39.8 & 25.7 & --\\
Source verification & 438 & 113 & 36.3 (41) & 64.6 & 2.7 & 24.8 & 27.4 & --\\
Score type & 438 & 117 & 35.9 (42) & 63.2 & 3.4 & 24.8 & 27.4 & 16.9\\
Benchmark components & 408 & 117 & 37.6 (44) & 63.2 & 2.6 & 26.5 & 29.6 & 15.3\\
Complete extraction & 823 & 117 & 37.6 (44) & 63.2 & 1.7 & 27.4 & 26.8 & 15.5\\
\bottomrule
\end{tabular}
\end{table}

\paragraph{After preliminary results: score type.}
Two unresolved fields had defaulted to single-benchmark scores. On the same day, a review of the original tables resolved or revised seven classifications. Averages across subsets of one benchmark now count as single-benchmark scores, and averages across distinct benchmarks form a separate score type. Matching requires a resolved type. Simply omitting the two unresolved cases would have given 39/111 (35.1\%) above the median-based threshold.

\paragraph{After preliminary results: benchmark components.}
Three sources on ALFWorld, a household-task benchmark for agents, reported six task types and an overall score. The extraction cap had admitted component columns for smaller models but not larger ones. On 27 December 2026 we applied the overall-score rule uniformly, which removed 30 component entries. Median agent-task spreads fell from 4.71 to 1.94 points at up to 2B parameters and from 4.62 to 1.64 at 2--5B.

\paragraph{After preliminary results: complete extraction.}
The cap had kept eligible entries out of the table, since 17 of the 30 sources had reached it. On 29 December 2026 we fixed the rule that every eligible spread enters, kept all other criteria, and extracted the 30 sources again without a cap. GPT-6.1 Terra and GPT-6 Luna found 1,925 rows with a printed spread or individual runs. Of these, 831 are eligible, and eight of them are exactly zero, which leaves 823. The most common reasons for exclusion are component columns (186 rows), repeats of a number printed elsewhere in the paper, scores that are not a share of test items, and earlier checkpoints of the same runs. The extraction also added three contributions at 5--10B from papers that were already sources for other sizes or tasks. Setting medians moved by up to 1.62 points: from 1.94 to 2.74 for agent tasks at up to 2B, from 1.64 to 3.26 at 2--5B, and from 2.92 to 1.94 at 5--10B. One matched gain rose above the median-based threshold and another fell below it. Keeping the zero spreads leaves the matched counts as they are.

We also examined 46 further main-sample papers whose codes or text mentioned repeated runs, and none qualifies as a source. Twelve print an accuracy spread without saying whether the seeds concern training or evaluation. The others print no spread, or one that comes from repeated evaluation, from a reward model or from scores that are not a share of a fixed set of test items. With the twelve unclear papers added, 43 of the 117 gains (36.8\%) would exceed the median-based threshold.

\paragraph{After preliminary results: repetition categories.}
Also on 29 December 2026, a separate Claude agent reviewing this manuscript found one sampled paper coded as repeated training whose three seeds belong to experiments on robot control and open-world exploration. Rereading also showed that scores such as pass@32 had been coded inconsistently. We therefore added two rules to the manual (Appendix~\ref{app:manual}): a statement about seeds counts only for the experiments it describes, and scores computed from several sampled answers count as evaluation repetition. We applied both to all 292 papers, whichever way the category moved. A text search for such scores supplemented the rereading. The category changed for 31 papers. The number of repeated-training papers stayed at 31, because one paper left the category and another, which retrains its main comparison with four seeds in a robustness section and had been coded as having no statement, entered it. The evaluation-only category grew from 116 to 145 papers: 22 of the added papers came from the category without a statement, six from the single-run category, and one from repeated training. Another paper moved from no statement to a single run.

\paragraph{Exploratory analyses.}
On 27 December 2026 we added the reversal estimate of Section~\ref{sec:reversal}, Figure~\ref{fig:gains} and the single-reader comparison in Appendix~\ref{app:checks}. By 29 December 2026 we had also added the analyses that leave out a paper's own spread or a group of sources, add the unclear sources, read unlabelled values as standard errors, draw the source papers again, or take the second-largest source. None of these was prespecified.

For the reversal estimate, we replaced the flat prior with two normal priors on the true difference divided by $s$, one with a fitted mean and variance and one centered at zero. For the first, maximum likelihood on the 117 matched gains, over a grid with steps of 0.05, gives a mean of 2.30 and a standard deviation of 3.95, and the expected number of reversals at the median $s$ is then 14.2. Four gains exceed ten standard deviations in size and widen this prior; without them it gives 12.8. For the zero-centered prior, the variance is the mean of $(g/s)^2-v$ over the same gains, and it gives 16.4. Averaging the reversal probability over the standard deviations of the source papers in the cell, in place of their median, gives 18.8.

\section{Coding and source checks}
\label{app:checks}
\subsection{Development reference}
Three Claude Opus 5.5 agents produced the development reference from full text under the earlier manual, without seeing the tested readers' outputs or pilot labels. Eleven papers had at least one low-confidence reference field. The tested readers were Claude Haiku 5.5 and GPT-6 Luna, and Table~\ref{tab:dev} reports their agreement with that reference. Two codings agree on the gain when both report no numeric gain or when their values are within 0.1 percentage points.

\begin{table}[htbp]
\caption{Development-set agreement with the model-generated reference under the earlier manual. Intervals are Wilson 95\% intervals.}
\label{tab:dev}
\centering
\small
\begin{tabular}{@{}lcc@{}}
\toprule
Agreement with the reference & Haiku 5.5 & GPT-6 Luna\\
\midrule
Repeated-training status & 57/60 (95.0\%; 86.3--98.3) & 56/60 (93.3\%; 84.1--97.4)\\
Main gain, corrected scoring & 52/60 (86.7\%; 75.8--93.1) & 54/60 (90.0\%; 79.9--95.3)\\
Main gain, original scoring & 44/60 (73.3\%) & 38/60 (63.3\%)\\
Exact repetition category & 54/60 (90.0\%) & 51/60 (85.0\%)\\
\bottomrule
\end{tabular}
\end{table}

The original scoring counted some valid gains as missing. The earlier manual had not fixed the allowed gain-status labels, and the scorer accepted only ``numeric,'' so outputs such as ``OK'' or ``computed'' were rejected. Corrected scoring treats an explicit missing-value status as missing and otherwise uses the extracted values. The two initial readers agreed with each other on repeated-training status in 57/60 papers, including two agreements that differed from the reference, and on gain in 50/60, including one agreement that differed from the reference.

The development full-text eligibility check found four of 60 frame-labelled papers outside the training-method scope (6.7\%; 2.6--15.9\%): two theory papers without training, one inference-time method and one decoding method. Two further papers lay near the scope boundary. In the main sample, eligibility is therefore coded from the full text with the revised manual.

\subsection{Main-sample and variability checks}
Both initial readers returned parseable records for all 300 papers. Of the 160 third readings, 27 were made only because of the random draw. For these 27, the third reader agreed with the initial consensus on eligibility, repeated-training status and gain, and for each field the Wilson 95\% interval for disagreement is 0--12.5\%. The exact five-category classification differed in two cases.

Table~\ref{tab:single} compares the final codes with each initial reader in isolation. Repeated-training shares range from 9.5\% to 10.8\%, and all three median gains are 1.9 points. The evaluation-only share is 7.2--8.2 percentage points lower for the individual readers, whose codes predate the later check of the repetition categories.

\begin{table}[htbp]
\caption{Sensitivity to reader choice. For the threshold rows, individual readers use one training run per score; the final analysis uses the assigned counts.}
\label{tab:single}
\centering
\small
\begin{tabular}{@{}lrrr@{}}
\toprule
 & Final codes & Haiku 5.5 alone & GPT-6 Luna alone\\
\midrule
Eligible papers & 292 & 288 & 296\\
Repeated training & 31/292 (10.6\%) & 31/288 (10.8\%) & 28/296 (9.5\%)\\
\quad plus unclear & 44/292 (15.1\%) & 46/288 (16.0\%) & 50/296 (16.9\%)\\
Evaluation only, of papers with repetition & 145/189 (76.7\%) & 100/146 (68.5\%) & 114/164 (69.5\%)\\
Median gain, points ($n$) & 1.9 (240) & 1.9 (230) & 1.9 (242)\\
\midrule
Above threshold, $s=0.5$ & 64.2\% & 65.7\% & 62.8\%\\
Above threshold, $s=1$ & 34.2\% & 33.9\% & 31.8\%\\
Above threshold, $s=2$ & 14.6\% & 13.5\% & 13.6\%\\
\bottomrule
\end{tabular}

\end{table}

The entry-by-entry recheck of the first extraction excluded 70 entries: 17 from a sweep over method variants in a paper that reports that its seeds had not taken effect, 12 supervised-training controls, ten that the source had taken from another paper, ten style scores, seven intermediate checkpoints, six reward-model accuracy entries and eight others (survivor-only rows, duplicates, rows with changing denominators, bounds on fitted parameters, and a row trained only with supervision). We found no transcription errors in the means or standard deviations. Entries were excluded because of what their spread measured or because they were not independent evidence. Criteria clarified during checking were applied across papers and carried over to the complete extraction.

GPT-6 Astra, a separate AI reader that did not see the earlier verdicts, classified 159 entries of the first extraction from 12 randomly selected source papers under the same rules. It agreed on all 159, including 12 exclusions. The three hardest cases fell outside that check and were adjudicated by one model: the ineffective-seed variant sweep, a mixture of style and accuracy measures, and supervised controls alongside an RL method.

The complete extraction had its own check. The decisions on its rows were made by Claude Opus 5.6. A separate instance of that model, which did not see them, judged all 414 rows with a printed spread from ten randomly selected sources. It agreed on 389 and found no transcription error. The other 25 rows belong to five configurations of one paper that does not state their run count; three runs had been assumed. These rows are now excluded, as for other papers, and the 823 entries do not contain them.

Another instance recoded the repetition category of 60 papers without seeing the final codes: the 32 whose category had been changed at that point, 14 whose category had been kept although a reader disagreed, and 14 drawn at random from the rest. It agreed with the final codes on 53 of the 60, including 30 of the 32 changes and 12 of the 14 random papers, and with the codes from before the recheck on 25. Two of the seven disagreements concerned repeated-training status. One disagreement led to a correction: ``best of 128/256/512 generations'' had been read as several answers per question, but the numbers are generation lengths, so that paper returned to the category without a statement. After Claude Opus 5.6 had reread the passages behind the other six, their codes stayed.

\section{Standard-deviation synthesis}
\label{app:sd}
For each eligible entry, let $n$ be the number of training runs. A reported standard error becomes $s=\mathrm{SE}\sqrt{n}$; a 95\% confidence-interval half-width $h$ becomes $s=h\sqrt{n}/t_{0.975,n-1}$. Reported individual scores yield their sample standard deviation. A range is converted using the expected range of independent standard-normal draws for the reported run count, when that count is between two and ten. An unlabelled $\pm$ is read as a standard deviation and flagged; a spread of exactly zero is excluded. Fractions are converted to percentage points. Entries without a usable spread, run count, size or task cannot enter the synthesis. One source, whose runs nest student seeds in teacher seeds, gives only a lower bound on their number \cite{sundaram2026teachingmodelsteachthemselves}. We use the bound for its 105 entries, and without this source the matched result is still 44/117.

Under a normal sampling model, the small-sample correction used for the primary summary is
\begin{equation}
 s^{\mathrm{adj}}_j =
 \frac{s_j}{\left(1-\frac{2}{9(n_j-1)}\right)^{3/2}}.
\end{equation}
We then take the median of $s^{\mathrm{adj}}_j$ within a paper, separately for each setting and each cell, and the median of those values across source papers. The minimum and maximum refer to these paper-level summaries. The correction approximates the median bias of a sample standard deviation under normality; it does not address nonnormal training failures. For the RMS sensitivity analysis, which was also prespecified, the within-paper value is
\begin{equation}
 s^{\mathrm{RMS}}=
 \sqrt{\frac{\sum_j (n_j-1)s_j^2}{\sum_j(n_j-1)}}.
\end{equation}
We take the median of these paper-level RMS values. This analysis uses unadjusted standard deviations, so it differs from the primary summary in both aggregation and small-sample treatment. Entries may share runs, so their number is not a count of independent replications. Appendix~\ref{app:sources} pools score types; matching repeats the calculation separately by type.

\subsection{Using the variability table}
\label{app:lookup}
\begin{figure}[htbp]
\centering
\includegraphics[width=0.62\linewidth]{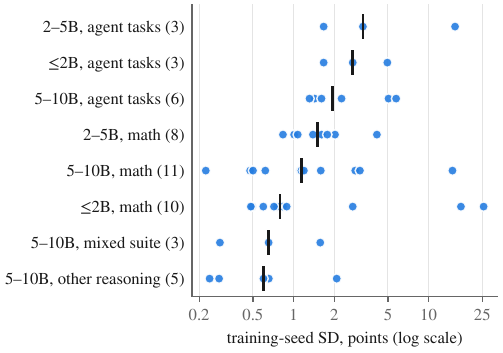}
\caption{Corrected paper medians (blue) and setting medians (black). Parentheses count papers. The log axis shows standard deviations in percentage points.}
\label{fig:seed}
\Description{Individual paper estimates and eight setting medians on a logarithmic scale. The medians range from 0.60 points for other reasoning to 3.26 points for agent tasks.}
\end{figure}

Figure~\ref{fig:seed} pools score types. For the 117 gains in Figure~\ref{fig:gains}, Table~\ref{tab:thresholds} converts the score-specific medians in Table~\ref{tab:seed} to thresholds. Sources may contribute to several cells.

\paragraph{Worked example.}
For a two-point gain on 5--10B mathematics tasks, the reference spread is 0.72 points across benchmarks and 1.14 for a single benchmark. With two runs per method the thresholds from the unrounded spreads are 1.41 and 2.24 points, so the gain clears the first and falls short of the second. For unequal counts use Equation~\ref{eq:threshold}.

\begin{table}[htbp]
\caption{Matching cells and thresholds in points. ``Range'' gives the smallest and the largest source in the cell. Each paper's median is recomputed within the cell, so a cell can extend beyond the range of its setting in Table~\ref{tab:seed}. Thresholds are computed from the unrounded cell medians $s$ as $1.96s\sqrt{2/r}$ for $r$ independent runs per method. The primary analysis uses each comparison's assigned counts (Equation~\ref{eq:threshold}).}
\label{tab:thresholds}
\centering
\small
\setlength{\tabcolsep}{6pt}
\renewcommand{\arraystretch}{1.0}
\begin{tabular}{@{}lllrrrrrrr@{}}
\toprule
 & & & & & & & \multicolumn{3}{c}{Threshold}\\
\cmidrule(l){8-10}
Size & Task & Score & Sources & Gains & $s$ & Range & $r=1$ & $r=3$ & $r=5$\\
\midrule
5--10B & Other reasoning & Single & 5 & 1 & 0.60 & 0.28--2.09 & 1.66 & 0.96 & 0.74\\
5--10B & Mixed suite & Average & 3 & 11 & 0.65 & 0.29--1.58 & 1.81 & 1.05 & 0.81\\
5--10B & Mathematics & Average & 4 & 33 & 0.72 & 0.48--3.16 & 1.99 & 1.15 & 0.89\\
$\le$2B & Mathematics & Single & 9 & 23 & 0.84 & 0.49--25.57 & 2.32 & 1.34 & 1.04\\
2--5B & Mathematics & Average & 4 & 12 & 0.90 & 0.24--1.78 & 2.51 & 1.45 & 1.12\\
5--10B & Mathematics & Single & 11 & 12 & 1.14 & 0.22--15.03 & 3.17 & 1.83 & 1.42\\
2--5B & Mathematics & Single & 6 & 7 & 1.54 & 1.05--4.14 & 4.27 & 2.46 & 1.91\\
5--10B & Agent tasks & Single & 6 & 6 & 1.94 & 1.31--5.75 & 5.37 & 3.10 & 2.40\\
$\le$2B & Agent tasks & Single & 3 & 10 & 2.74 & 1.67--4.95 & 7.61 & 4.39 & 3.40\\
2--5B & Agent tasks & Single & 3 & 2 & 3.26 & 1.67--15.71 & 9.05 & 5.22 & 4.05\\
\bottomrule
\end{tabular}

\end{table}

\section{Sources of the variability table}
\label{app:sources}
Table~\ref{tab:sources} identifies every contributing source by citation, including settings with too few sources for matching. The count $N$ gives the number of entries; one paper can contribute to several settings. Standard deviations are corrected and in percentage points. A value is the median over all entries of the paper in the setting, including those for single benchmarks, so it can differ from the spread of the paper's headline average.

\begin{table}[htbp]
\caption{Sources and contributions to the variability table. A paper can appear in several settings. U marks contributions containing an unlabelled $\pm$ value, S all other contributions; conversions follow Appendix~\ref{app:sd}.}
\label{tab:sources}
\centering
\small
\setlength{\tabcolsep}{3pt}
\renewcommand{\arraystretch}{1.20}
\renewcommand{\arraystretch}{0.93}
\begin{tabular*}{0.475\linewidth}[t]{@{\extracolsep{\fill}}llrrc@{}}
\toprule
Setting & Ref. & $N$ & SD & Type\\
\midrule
$\le$2B, agent tasks & \cite{djuhera2026tsrtrajectorysearchrolloutsmultiturn} & 18 & 1.67 & S\\
 & \cite{peng2026hiperhierarchicalreinforcementlearning} & 8 & 4.95 & U\\
 & \cite{zhu2026gagpogeneralizedadvantagegrouped} & 18 & 2.74 & S\\
\addlinespace[3pt]
2--5B, agent tasks & \cite{bredis2025enhancingvisionlanguagemodeltraining} & 3 & 15.71 & S\\
 & \cite{djuhera2026tsrtrajectorysearchrolloutsmultiturn} & 75 & 1.67 & S\\
 & \cite{wang2026t2pouncertaintyguidedexplorationcontrol} & 10 & 3.26 & U\\
\addlinespace[3pt]
5--10B, agent tasks & \cite{bredis2025enhancingvisionlanguagemodeltraining} & 2 & 5.05 & S\\
 & \cite{jiang2026bootstrappingtaskspacesselfimprovement} & 5 & 1.43 & S\\
 & \cite{djuhera2026tsrtrajectorysearchrolloutsmultiturn} & 8 & 1.61 & S\\
 & \cite{peng2026hiperhierarchicalreinforcementlearning} & 5 & 1.31 & U\\
 & \cite{wang2026t2pouncertaintyguidedexplorationcontrol} & 8 & 5.75 & U\\
 & \cite{zhu2026gagpogeneralizedadvantagegrouped} & 18 & 2.27 & S\\
\addlinespace[3pt]
$\le$2B, code & \cite{huang2025rapidefficientreinforcementlearning} & 13 & 2.15 & S\\
\addlinespace[3pt]
2--5B, code & \cite{chen2025selfquestioninglanguagemodels} & 5 & 2.63 & S\\
 & \cite{oh2026futurepolicyapproximationoffline} & 12 & 0.19 & S\\
\addlinespace[3pt]
5--10B, code & \cite{chen2025selfquestioninglanguagemodels} & 1 & 2.74 & S\\
\addlinespace[3pt]
$\le$2B, general & \cite{lu2026uncoveringcrossobjectiveinterferencemultiobjective} & 12 & 3.10 & S\\
\addlinespace[3pt]
$\le$2B, math & \cite{ma2025reinforcedcontextorderrecovery} & 2 & 0.84 & S\\
 & \cite{huang2025rapidefficientreinforcementlearning} & 13 & 0.60 & S\\
 & \cite{zeng2026shrinkingvarianceshrinkagebaselines} & 18 & 0.75 & S\\
 & \cite{lu2026uncoveringcrossobjectiveinterferencemultiobjective} & 12 & 2.74 & S\\
 & \cite{mahrooghi2026goldilocksrltuningtask} & 2 & 0.49 & S\\
 & \cite{li2026posttrainingalgorithmsactuallydiffer} & 5 & 0.89 & S\\
 & \cite{gadetsky2026unsupervisedprocessrewardmodels} & 15 & 0.72 & S\\
 & \cite{yoo2026rolloutleveladvantageprioritizedexperiencereplay} & 16 & 0.48 & S\\
 & \cite{lee2026penalizingmistakesstabilizingefficiency} & 1 & 25.57 & S\\
 & \cite{lian2026standardevaluationmissessmallmodel} & 3 & 17.36 & S\\
\bottomrule
\end{tabular*}\hfill
\begin{tabular*}{0.475\linewidth}[t]{@{\extracolsep{\fill}}llrrc@{}}
\toprule
Setting & Ref. & $N$ & SD & Type\\
\midrule
2--5B, math & \cite{chen2025selfquestioninglanguagemodels} & 10 & 2.03 & S\\
 & \cite{jiang2026bootstrappingtaskspacesselfimprovement} & 5 & 0.84 & S\\
 & \cite{oh2026futurepolicyapproximationoffline} & 24 & 1.01 & S\\
 & \cite{sundaram2026teachingmodelsteachthemselves} & 100 & 1.39 & S\\
 & \cite{li2026dyjrpreservingdiversityreinforcement} & 27 & 1.07 & S\\
 & \cite{li2026posttrainingalgorithmsactuallydiffer} & 1 & 4.14 & S\\
 & \cite{li2026castnonprivilegedclippedasymmetric} & 3 & 1.62 & S\\
 & \cite{yoo2026rolloutleveladvantageprioritizedexperiencereplay} & 8 & 1.78 & S\\
\addlinespace[3pt]
5--10B, math & \cite{park2026cliplowincreasesentropycliphigh} & 30 & 2.86 & S\\
 & \cite{liu2026dualuncertaintyguidedpolicylearning} & 6 & 0.22 & S\\
 & \cite{yang2025traposemisupervisedreinforcementlearning} & 7 & 0.48 & U\\
 & \cite{sundaram2026teachingmodelsteachthemselves} & 5 & 1.12 & S\\
 & \cite{zhu2026dfposcalingvaluemodeling} & 5 & 0.62 & S\\
 & \cite{lu2026uncoveringcrossobjectiveinterferencemultiobjective} & 5 & 15.03 & S\\
 & \cite{wei2026efficienttokenlevelpolicyoptimization} & 6 & 1.14 & U\\
 & \cite{li2026tokenslearnalikeattention} & 15 & 1.59 & U\\
 & \cite{li2026explorationdrivenoptimizationtesttimelarge} & 8 & 0.50 & S\\
 & \cite{gadetsky2026unsupervisedprocessrewardmodels} & 18 & 1.19 & S\\
 & \cite{samanta2026creditassignmentresetslanguage} & 31 & 3.10 & S\\
\addlinespace[3pt]
$>$10B, math & \cite{samanta2026creditassignmentresetslanguage} & 29 & 1.43 & S\\
\addlinespace[3pt]
$\le$2B, mixed suite & \cite{lian2026standardevaluationmissessmallmodel} & 9 & 8.93 & S\\
\addlinespace[3pt]
5--10B, mixed suite & \cite{zhu2026dfposcalingvaluemodeling} & 1 & 0.29 & S\\
 & \cite{wei2026efficienttokenlevelpolicyoptimization} & 2 & 0.65 & S\\
 & \cite{liang2026dataflexrlevaluationplatformrlvr} & 40 & 1.58 & S\\
\addlinespace[3pt]
$\le$2B, other reasoning & \cite{ma2025reinforcedcontextorderrecovery} & 2 & 0.15 & S\\
\addlinespace[3pt]
5--10B, other reasoning & \cite{liu2026dualuncertaintyguidedpolicylearning} & 6 & 0.28 & S\\
 & \cite{yang2025traposemisupervisedreinforcementlearning} & 4 & 0.66 & U\\
 & \cite{zhu2026dfposcalingvaluemodeling} & 4 & 0.24 & S\\
 & \cite{wei2026efficienttokenlevelpolicyoptimization} & 8 & 0.60 & S\\
 & \cite{samanta2026creditassignmentresetslanguage} & 48 & 2.09 & S\\
\addlinespace[3pt]
$>$10B, other reasoning & \cite{samanta2026creditassignmentresetslanguage} & 48 & 3.22 & S\\
\bottomrule
\end{tabular*}

\end{table}
\end{document}